\documentclass{article}

\usepackage{xcolor}
\usepackage[final]{corl_2026}
\usepackage{hyperref}
\usepackage{amsmath,amsfonts,amssymb}
\usepackage{algorithmic}
\usepackage{algorithm}
\usepackage{array}
\usepackage{textcomp}
\usepackage{booktabs}
\usepackage{url}
\usepackage{verbatim}
\usepackage{graphicx}
\usepackage{float}
\usepackage{tikz}
\usetikzlibrary{arrows.meta,positioning,shapes.geometric,calc,fit}
\usepackage{pgfplots}
\pgfplotsset{compat=1.17}
\usepackage{pifont}
\newcommand{\cmark}{\textcolor{green!60!black}{\ding{51}}}
\newcommand{\xmark}{\textcolor{red}{\ding{55}}}

\hypersetup{hypertexnames=false,hidelinks}

\begin{document}

\title{SCOUT: A Robot-Aware Deployment Framework for Open-Vocabulary Detection on Resource-Constrained Mobile Robots}

\author{\hspace{-25pt}
Abdul Basit, Salma Alsaghir, Yasmine Elsisi, Ahbab Al Mohammad Siddiquee, Muhammad Shafique \\
\textit{ \hspace{-25pt} eBRAIN Lab, Division of Engineering, New York University Abu Dhabi (NYUAD)}, Abu Dhabi, UAE
\\
\hspace{-25pt} \{abdul.basit, saa9125, yme2013, aas10205, muhammad.shafique\}@nyu.edu
}

\maketitle
\begin{abstract}
Open-vocabulary detectors (OVDs) promise language-specified object search on mobile robots, but benchmark accuracy alone does not determine whether a model can close the perception--navigation loop on embedded hardware. 
We present \textbf{SCOUT}, a robot-aware deployment framework and evaluation protocol that couples three gates into a deploy/reject decision: open-vocabulary benchmark performance, embedded runtime/resource feasibility, and closed-loop robot behavior. 
The embedded gate explicitly measures the physical consequences of perception through detector rate, latency tails, resource use, and perception gap, the distance traveled between semantic updates. 
SCOUT is instantiated on an AgileX LIMO object-search stack combining RGB-D perception, target localization, exploration, and recovery behaviors. 
Across offline benchmarks, Unity indoor simulation, Jetson Orin Nano profiling, and 40 controlled real-robot trials on the AgileX Simulation Table over four object classes, we find that transformer compression that preserves benchmark performance does not imply deployability: OWLv2/OWL-style FP32 and 10-layer FP16 variants run at only 0.32--0.39\,Hz on the robot, producing 0.52--0.63\,m perception gaps at 0.2\,m/s. 
By contrast, YOLO-World-S FP16 reaches 6.67\,Hz with 136.9\,ms p95 latency and a 3.0\,cm perception gap, making it the only evaluated configuration that satisfies the robot-derived physical deployment gate (5 Hz/200 ms). 
The real-robot trials further separate semantic deployability from navigation robustness: for the configuration that passes SCOUT's gate, residual failures are dominated by collision, immobilization, and timeout events rather than semantic false-goal selection.
These results show that OVD deployment for mobile robots is a robot-level co-design problem: model selection must account for perception gap, latency tails, resource envelopes, and downstream navigation failures rather than benchmark accuracy alone.
\end{abstract}

\keywords{open-vocabulary detection, robot learning, embedded perception, mobile robots, model deployment}

\section{Introduction}

Mobile robots increasingly need to search for objects specified at run time: ``\textit{find the cup}'', ``\textit{inspect the fire extinguisher}'', or ``\textit{locate the tool on the table}.''
OVDs are a natural interface for such instructions because categories are supplied through language rather than fixed training labels~\cite{radford2021learning,jia2021align,minderer2022simple,minderer2023scaling,liu2023grounding,cheng2024yolo}.
However, the deployment bottleneck is not only semantic accuracy.
On a mobile robot, perception competes with SLAM and mapping infrastructure~\cite{labbe2019rtabmap}, planning, control, memory, power, and thermal headroom; a detector that is accurate on static images may be unusable if it updates too slowly for closed-loop navigation.
While prior work has advanced open-vocabulary recognition and language-conditioned robot navigation~\cite{werby2024hierarchical,findanything,rana2023sayplan,yenamandra2023homerobot}, deployment on small mobile robots additionally requires OVDs to arrive within the timing and resource envelope of the navigation loop.

This paper studies that bottleneck through \textbf{SCOUT}, a robot-aware deployment framework that converts OVD selection from an offline accuracy comparison into a three-gate deploy/reject decision grounded in benchmark semantic performance, embedded feasibility, and closed-loop robot behavior.
The core observation is simple: detector rate becomes a physical distance.
At the 0.2\,m/s cruise speed used in our AgileX LIMO experiments, the measured 0.32--0.39\,Hz OWL-family transformer rates correspond to 0.52--0.63\,m of robot travel between semantic updates, while YOLO-World-S FP16 reduces the gap to 3.0\,cm.
This perception gap exposes a direct physical consequence of perception: the robot either moves with fresh object evidence or must search and replan through stale detections.

SCOUT operationalizes this decision through a staged evaluation.
It first measures open-vocabulary benchmark performance across model variants and compression settings on COCO/LVIS, ODinW robotics domains, and Unity indoor simulation; then profiles candidate detectors on the Jetson Orin Nano; finally, only configurations satisfying the robot-derived physical deployment gate are run in closed-loop robot search.
The physical gate is derived from the robot's cruise speed and control requirements: on our platform, detectors must sustain at least 5\,Hz with p95 latency below 200\,ms, limiting semantic-update travel to a few centimeters at nominal speed.
The real-robot implementation maintains map-frame target hypotheses from RGB-D detections, alternates between frontier/coverage exploration and target-directed navigation, and applies candidate validation, spatial rejection memory, and recovery behaviors to handle false goals and navigation stalls.

\textbf{Novel Contributions:}
(1) We formulate OVD deployment as a three-gate deploy/reject decision that couples open-vocabulary benchmark performance, embedded runtime/resource feasibility, and closed-loop robot behavior, with perception gap as a physically interpretable link between detector rate and robot motion.
(2) We instantiate SCOUT in a closed-loop AgileX LIMO object-search system that exposes how detector timing and target-localization errors propagate into target pursuit, recovery, and navigation failure modes.
(3) We provide a multi-level evaluation spanning open-vocabulary benchmarks, Unity simulation, Jetson Orin Nano runtime/resource profiling, and 40 real-robot search trials on the AgileX Simulation Table over four object classes and five marked placements.
(4) We show that deployability can diverge from the static-accuracy ranking: OWL-family transformer variants that retain benchmark performance fail the robot-derived physical deployment gate, while YOLO-World-S FP16 satisfies the rate and latency constraints needed for closed-loop search.

\section{Related Work}
\label{sec:related}

\textbf{Open-vocabulary robot perception:}
Open-vocabulary detectors such as OWL-ViT/OWLv2~\cite{minderer2022simple,minderer2023scaling}, GroundingDINO~\cite{liu2023grounding}, and YOLO-World~\cite{cheng2024yolo} connect image regions to language prompts, making them attractive perception modules for language-specified robot tasks.
Recent robot systems use language-aware perception for open-vocabulary scene representations~\cite{werby2024hierarchical,clipfields,raychaudhuri2024nlslam}, language-conditioned planning and object search~\cite{findanything,findthis,rana2023sayplan,yenamandra2023homerobot,rover,ovamos}, and robotic inspection~\cite{cai2023roboauditor,cai2025roboauditorllm}.
These works demonstrate the value of language-aware perception for embodied behavior, but embedded detector feasibility is often not treated as an explicit deploy/reject criterion.
SCOUT instead asks when an OVD is accurate enough, fast enough, and compatible with onboard resource limits to close the perception--navigation loop on a small mobile robot. Table~\ref{tab:positioning} summarizes a representative subset.
Unlike work focused primarily on semantic mapping or object-search policies, SCOUT explicitly couples OVD choice to embedded feasibility and closed-loop search behavior.

\begin{table}[ht]
    \setlength{\tabcolsep}{2.4pt}
    \scriptsize
    \centering
    \caption{Positioning relative to representative open-vocabulary robot systems. Online semantic perception denotes semantic features updated from live sensor observations during task execution, rather than queried from a prebuilt scene representation. Deploy gate denotes detector rate, latency tails, and resource use as explicit accept/reject criteria; $\sim$ marks partial runtime or onboard-feasibility consideration without a detector-level gate.}
    \label{tab:positioning}
    \begin{tabular}{@{}lccccc@{}}
        \toprule
        \textbf{Method} & \textbf{Semantic component} & \textbf{Online sem.} & \textbf{Search/policy} & \textbf{Real robot} & \textbf{Deploy gate} \\
        \midrule
        HOV-SG~\cite{werby2024hierarchical} & OV scene graph & \xmark & -- & \cmark & \xmark \\
        CLIP-Fields~\cite{clipfields} & CLIP field & \xmark & -- & \cmark & \xmark \\
        FindAnything~\cite{findanything} & eSAM+CLIP & \cmark & Exploration & \cmark & $\sim$ \\
        SayPlan~\cite{rana2023sayplan} & Scene graph/LLM & \xmark & LLM & \cmark & \xmark \\
        HomeRobot~\cite{yenamandra2023homerobot} & Detic & \cmark & RL/heuristic & \cmark & \xmark \\
        ROVER~\cite{rover} & GroundingDINO & \cmark & Frontier & \cmark & $\sim$ \\
        \textbf{SCOUT} & \textbf{Profiled OVD candidates} & \cmark & \textbf{Frontier/coverage} & \cmark & \cmark \\
        \bottomrule
    \end{tabular}
\end{table}

\textbf{Efficient OVD deployment and compression:}
Because OWL-family OVDs inherit large vision-language transformer backbones, token pruning, layer removal, and quantization are natural compression candidates.
Efficient-transformer and compression methods, including DynamicViT~\cite{rao2021dynamicvit}, EViT~\cite{liang2022evit}, ToMe~\cite{bolya2023token}, LPViT~\cite{xu2023lpvit}, post-training quantization and quantization-aware training (PTQ/QAT)~\cite{jacob2018quantization}, and SmoothQuant~\cite{xiao2023smoothquant}, reduce precision or computation but are commonly validated through offline inference metrics.
Although these methods are not specific to robotics, they provide useful tools for constructing candidate OVD configurations.
For mobile object search, offline efficiency is insufficient: a slow detector increases the distance traveled between semantic updates, shifts when goals are selected, and changes when recovery behaviors are triggered.
SCOUT complements compression and efficiency benchmarks by connecting model choices to perception gap, latency tails, resource envelopes, and downstream navigation failures.

\section{SCOUT Methodology}
\label{sec:method}

\textbf{SCOUT gates:}
SCOUT takes detectors $\mathcal{M}$, compression choices $\mathcal{C}$, datasets $\mathcal{D}$, and robot constraints as input, and returns either a deployable configuration or a diagnostic rejection. It applies three gates: semantic performance under compression, embedded rate/latency/perception-gap/resource feasibility, and closed-loop robot behavior. For detector $m$ and configuration $c$, the semantic and embedded gates define the set of configurations eligible for robot evaluation:
\begin{equation}
(m,c)\in\mathcal{A}*{\mathrm{gate}}
\iff
G*{\mathrm{sem}}(m,c)\wedge
G_{\mathrm{rate}}(m,c)\wedge
G_{\mathrm{lat}}(m,c)\wedge
G_{\mathrm{gap}}(m,c)\wedge
G_{\mathrm{res}}(m,c).
\label{eq:deploy_opt}
\end{equation}
These gates denote
$\min_{D\in\mathcal{D}*{\mathrm{gate}}}R_D(m,c)\geq R*{\min}$,
$f_{\mathrm{det}}(m,c)\geq f_{\min}$,
$\ell_{95}(m,c)\leq\ell_{\max}$,
$d_{\mathrm{gap}}(m,c)\leq d_{\max}$,
and $\mathbf{q}*{\mathrm{res}}(m,c)\leq\mathbf{q}*{\max}$, respectively. Configurations in $\mathcal{A}_{\mathrm{gate}}$ are then evaluated by the robot gate using closed-loop outcomes such as success, timeout, collision, immobilization, and semantic false-goal selection.

The robot gate evaluates configurations that pass the semantic and embedded gates using logged closed-loop outcomes: success, timeout, collision, immobilization, and semantic false-goal selection. The terms in Eq.~\ref{eq:deploy_opt} denote benchmark retention on the gate set $\mathcal{D}*{\mathrm{gate}}\subseteq\mathcal{D}$, sustained detector rate $f*{\mathrm{det}}$, p95 end-to-end latency $\ell_{95}$, perception gap $d_{\mathrm{gap}}$, and resource envelope $\mathbf{q}*{\mathrm{res}}$. In our experiments, $\mathcal{D}*{\mathrm{gate}}$ contains the primary benchmark families used for semantic acceptance; Unity prompt checks and expensive ablations are treated as diagnostics rather than automatic rejection sets. The general SCOUT formulation allows $\mathbf{q}_{\mathrm{res}}$ to include multiple hard resource limits, but in this study memory is the enforced resource constraint while Jetson power and thermal telemetry are logged diagnostically. Configurations that fail a constraint receive a gate-specific rejection label, such as semantic-retention, rate, latency-tail, resource, or closed-loop behavior failure.

Retention is normalized to the corresponding uncompressed model on the same benchmark or diagnostic subset:
\begin{equation}
R_D(m,c)=100\cdot
\frac{\mathrm{metric}_D(m,c)}
{\mathrm{metric}*D(m,\mathrm{baseline})}.
\label{eq:retention}
\end{equation}
The threshold $R*{\min}$ is an application-level requirement, not a value tuned from robot outcomes. We therefore report retention together with absolute metrics so that high retention of a weak baseline is not mistaken for deployability. Here $\mathrm{metric}_D$ is the dataset-specific score, such as mAP/AP for COCO/LVIS-style detection, F1 for ODinW domains, and prompt-level detection or hallucination rates for Unity diagnostics.

\begin{figure}[t]
    \centering
    \includegraphics[width=\linewidth]{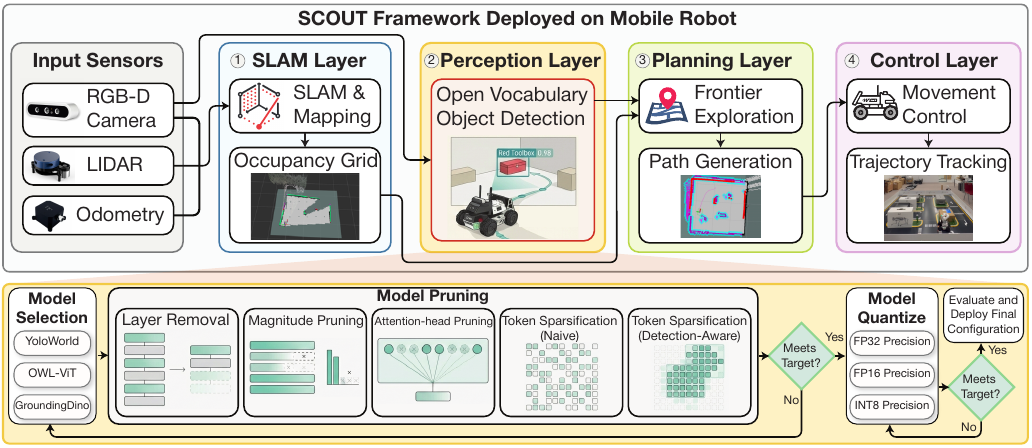}
    \caption{SCOUT couples the mobile-robot autonomy stack with a deploy/reject diagnostic loop. Sensor streams support mapping, open-vocabulary perception, exploration, path generation, and control, while the lower branch evaluates model families, structural compression, token sparsification, and precision choices before a configuration passes the physical deployment gate.}
    \label{fig:methodology}
\end{figure}

\textbf{Perception-gap gate:}
For mobile search, detector rate induces a physical perception gap,
$d_{\mathrm{gap}} = v_{\mathrm{robot}}/f_{\mathrm{det}},$
the distance traveled between semantic updates.
We treat rate and latency as separate constraints: $f_{\mathrm{det}}$ captures sustained semantic update frequency during robot runtime, while $\ell_{95}$ captures tail delay from image availability to usable detection output.
The embedded gate is derived from the robot's nominal cruise speed and a pre-specified semantic-update travel budget of $d_{\max}=4$\,cm.
At $v_{\mathrm{robot}}=0.2$\,m/s, this gives $f_{\min}=v_{\mathrm{robot}}/d_{\max}=5$\,Hz.
The p95 latency bound is set to the corresponding update period, $\ell_{\max}=200$\,ms, so accepted detectors both update quickly enough and avoid long latency tails that make target estimates stale.
Figure~\ref{fig:methodology} summarizes the resulting deploy/reject loop and shows how the SCOUT gates connect to the autonomy stack.

\section{Experimental Setup}
\label{sec:setup}

\textbf{Candidate detectors and benchmarks:}
We instantiate SCOUT with OWLv2-base-patch16-ensemble layer-removal, token-dropping, and precision variants, together with YOLO-World-S/X precision variants, all evaluated at batch size 1.
Static benchmarks use COCO val2017~\cite{lin2014coco} for mAP, LVIS~\cite{gupta2019lvis} for rare/common/frequent sensitivity, and 12 ODinW robotics domains~\cite{li2022glip} for out-of-distribution F1.
Within each benchmark comparison we keep prompts, input settings, confidence selection, and IoU/F1 protocol fixed across all configurations; dataset-specific metrics are reported in Sec.~\ref{sec:results} and the appendix.
Compression diagnostics include layer removal, token dropping, FP16, and component-level PTQ-INT8.
Compression choices are applied per model family when supported; unsupported, failed, or numerically unstable conversions are reported as diagnostic failures rather than silently excluded.
Expensive ablations are reported as diagnostic subsets and normalized with Eq.~\ref{eq:retention}.

\begin{figure}[ht]
    \centering
    \resizebox{\linewidth}{!}{%
    \begin{tikzpicture}[
        font=\sffamily\footnotesize,
        >=Latex,
        block/.style={
            draw=black!58,
            rounded corners=2pt,
            line width=0.55pt,
            align=center,
            inner xsep=4pt,
            inner ysep=4pt,
            minimum height=18mm,
            text width=2.82cm
        },
        badge/.style={
            circle,
            fill=black!72,
            text=white,
            inner sep=1.2pt,
            font=\sffamily\tiny\bfseries
        },
        conn/.style={-Latex, draw=black!62, line width=0.55pt, shorten >=1.5pt, shorten <=1.5pt}
    ]
        \node[block, fill=gray!10] (setup) at (0,0) {\textbf{Unity setup}\\[-1pt]2022.3 LTS, HDRP, Perception package};
        \node[block, fill=green!9] (inputs) at (3.35,0) {\textbf{Scene inputs}\\[-1pt]RGB-D camera, 18\,cm height, 60$^\circ$ FoV; 22 classes};
        \node[block, fill=orange!13] (rand) at (6.70,0) {\textbf{Domain randomization}\\[-1pt]Poisson-disk placement, 4--7\,m depth, rotation, hue, lighting};
        \node[block, fill=yellow!16] (capture) at (10.05,0) {\textbf{Capture loop}\\[-1pt]30 frames/iteration; frame 15 after settling; 100 iterations/env.};
        \node[block, fill=red!8] (labels) at (13.40,0) {\textbf{Labels}\\[-1pt]2D boxes, semantic masks, instance masks};
        \node[block, fill=gray!13] (final) at (16.75,0) {\textbf{COCO dataset}\\[-1pt]SOLO$\rightarrow$COCO, empty-frame filtering, 10\% QA; 1{,}500 images};

        \foreach \nname/\num in {setup/1,inputs/2,rand/3,capture/4,labels/5,final/6}
            \node[badge] at ($(\nname.north west)+(0.13,-0.13)$) {\num};

        \draw[conn] (setup) -- (inputs);
        \draw[conn] (inputs) -- (rand);
        \draw[conn] (rand) -- (capture);
        \draw[conn] (capture) -- (labels);
        \draw[conn] (labels) -- (final);
    \end{tikzpicture}}
    \caption{Unity synthetic dataset-generation pipeline for robot-like indoor simulation benchmarks.}
    \label{fig:unity_pipeline}
\end{figure}
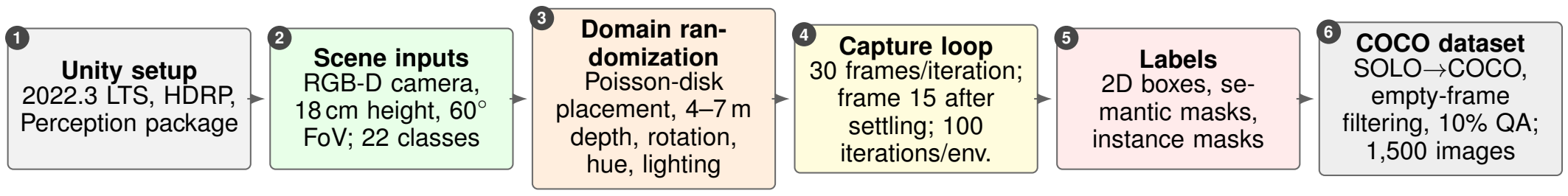

\textbf{Unity simulation protocol:}
Unity evaluation uses a 1{,}500-image indoor dataset with object placements, attribute prompts, and impossible prompts to test prompt robustness under a controlled robot-like visual domain before physical trials.
The generated labels include boxes, semantic masks, and instance masks exported to COCO format, while impossible prompts provide negative controls for open-vocabulary search behavior.
Fig.~\ref{fig:unity_pipeline} summarizes generation, and Appendix Fig.~\ref{fig:app_unity_dataset} shows representative rendered frames and masks.

\textbf{Robot platform and deployment stack:}
Real-robot runs use a physical AgileX LIMO on the AgileX Simulation Table, with RGB-D camera, LiDAR, wheel odometry, ROS occupancy-grid mapping, ROS move-base, and a Jetson Orin Nano.
For gate-passing configurations, a ROS-1 node runs YOLO-World locally, subscribes to RGB/depth/calibration/map/TF streams, and schedules detections from a 20\,Hz control loop.
The highest-confidence target box is projected with median in-box depth into the map frame, snapped within 0.3\,m to occupied map support when depth noise places it in free space, and fused by EMA into a target pose.
The map-support heuristic is applied uniformly across physical configurations and only maintains a navigable map-frame hypothesis; it does not alter detector outputs or benchmark evaluation.
The state machine alternates \textsc{Search} frontier/coverage goals with \textsc{Track} goals toward the target, rejects recently failed or revisited goals, and dwells after reaching viewpoints.
It stops at a 0.5\,m approach radius with 0.07\,m tolerance; short detector dropouts are bridged with the fresh map estimate, stale targets return to search, and immobilization triggers side/backward recovery.
Fixed parameters include 0.25 confidence threshold, EMA 0.3, 30\,s target timeout, 0.45\,m failed-goal radius, 32\,s search-goal timeout, 14\,s tracking timeout, and 20\,s immobilization trigger.

\textbf{Robot trial protocol:}
Controlled real-robot trials use four target classes (cup, bottle, aluminium can, tree) placed at five marked sites (\texttt{a}--\texttt{e}) on the AgileX Simulation Table from a fixed start pose; Appendix Fig.~\ref{fig:app_experimental_setup} shows the physical arena and object set.
Runs end in success, timeout, immobilization, collision, or navigation failure; success requires the target approach condition, immobilization uses the 20\,s displacement trigger, collision is physical contact/operator stop, and navigation failure is repeated move-base abort/no-plan behavior.
Mission outcomes are assigned by fixed runner labels and verified from the synchronized detector, navigation, and resource logs.
The runner restarts mapping, move-base, loggers, detector, and resource monitor per trial and records detector status, perception gap, Jetson resources, and outcome.
The task set contains 40 YOLO-World-S trials: 20 FP16 trials and 20 FP32 precision-control trials.
FP16 is the primary configuration satisfying the embedded deployment gate, while FP32 provides a matched precision-control condition across the same objects and locations.
Following SCOUT's staged protocol, transformer variants are retained for benchmark and latency diagnostics because they fail the embedded gate.

\section{Results}
\label{sec:results}

The results support three claims: benchmark and embedded rankings diverge; the perception-gap gate identifies detectors that can support continuous search at the robot speed without stop-and-detect behavior; and physical runs separate semantic deployability from navigation robustness.
We present the evidence in SCOUT order: semantic diagnostics, compression failure modes, embedded deployment gates, and closed-loop robot behavior.

\textbf{Benchmark and simulation diagnostics:}
Table~\ref{tab:benchmark_sim_summary} summarizes semantic-gate evidence.
On COCO, OWLv2 10L-FP16 preserves most of the 12-layer FP32 baseline while improving desktop throughput from 7.4 to 18.6\,FPS.
This is a strong static compression point, but it is not the final robot decision.
LVIS shows why structural edits must be conservative: rare-class F1 falls sharply at 9L, and the layer-0-only diagnostic collapses all frequency groups below useful operating levels.
ODinW and Unity test whether these conclusions survive robot-like distribution shift.
Supporting diagnostics are reported in Appendix Tables~\ref{tab:app_compression}--\ref{tab:app_robot_outcomes} and Figs.~\ref{fig:gap_sensitivity}--\ref{fig:robot_qualitative}; Appendix Fig.~\ref{fig:app_robot_task_diagnostics} adds path-length, timing, and resource views from the physical runs.

\begin{table}[ht]
    \centering
    \scriptsize
    \caption{Main benchmark and simulation diagnostics. Metrics are setting-specific and not directly comparable across rows; retention is relative to the matched baseline.}
    \label{tab:benchmark_sim_summary}
    \setlength{\tabcolsep}{3.2pt}
    \resizebox{\linewidth}{!}{%
    \begin{tabular}{llccc}
        \toprule
        \textbf{Setting} & \textbf{Configuration / comparison} & \textbf{Metric} & \textbf{Runtime} & \textbf{Key conclusion} \\
        \midrule
        COCO & OWLv2 12L-FP32 $\rightarrow$ 10L-FP16 & 49.4 $\rightarrow$ 47.9 mAP & 7.4 $\rightarrow$ 18.6 FPS & high retention with $2.51\times$ speedup \\
        COCO & OWLv2 10L-FP16 $\rightarrow$ 9L-FP16 & 47.9 $\rightarrow$ 40.5 mAP & 18.6 $\rightarrow$ 20.5 FPS & deeper layer removal is not worth the accuracy loss \\
        LVIS & 12L $\rightarrow$ 9L rare classes & 0.234 $\rightarrow$ 0.141 F1 & -- & rare categories are most sensitive to over-compression \\
        ODinW & 12-domain average & 0.390 $\rightarrow$ 0.397 F1 & -- & average transfer remains stable but domain spread matters \\
        Unity & OWLv2 10L-FP16 vs.\ YOLO-World-X FP16 & 0.213 vs.\ 0.275 F1 & 4.9 vs.\ 51.9 FPS & CNN-based OVD is stronger in robot-like indoor scenes \\
        Prompt & basic vs.\ attribute prompts on Unity & $-4.7$ to $-6.1$\% F1 & -- & attribute prompts remain a deployment stress test \\
        \bottomrule
    \end{tabular}}
\end{table}

\begin{figure}[ht]
    \centering
    \includegraphics[width=\linewidth]{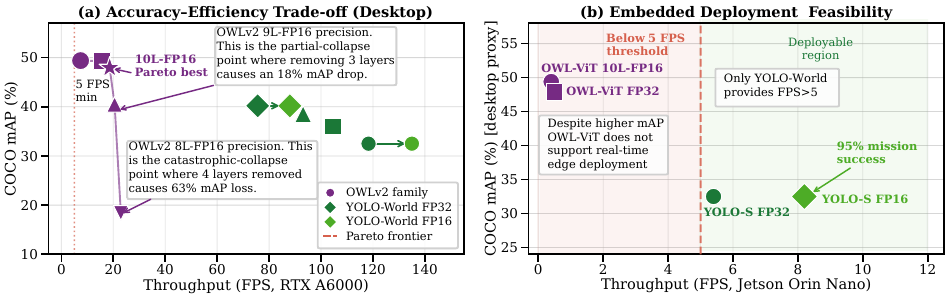}
    \caption{Accuracy--efficiency landscape across benchmark and deployment settings. The Pareto view makes the central SCOUT point visible: a configuration can be strong on desktop accuracy/throughput yet still fail the robot-derived physical deployment gate once Jetson throughput and perception gap are included.}
    \label{fig:pareto}
\end{figure}

Figure~\ref{fig:pareto} visualizes the mismatch as a Pareto frontier: the compressed transformer remains near the static benchmark frontier, but the robot-facing frontier shifts toward configurations with sufficient embedded update rate.
This is why SCOUT does not select directly from COCO mAP or desktop FPS.
The framework first uses benchmark-performance and simulation gates to reject clearly harmful compression, then uses Jetson profiling to determine whether a surviving detector can actually drive the robot.

\begin{figure}[ht]
    \centering
    \includegraphics[width=\linewidth]{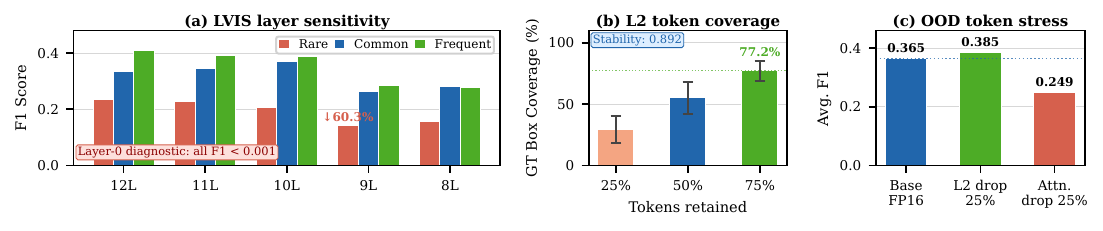}
    \caption{Structural diagnostics for OWLv2. (a) LVIS rare/common/frequent sensitivity under layer removal shows that rare categories degrade first. (b) L2 token sparsification preserves object coverage and cross-layer spatial stability. (c) On ODinW stress domains, naive L2 token dropping is more reliable than attention-derived saliency.}
    \label{fig:structural_analysis}
\end{figure}

\textbf{Compression failure analysis:}
Figure~\ref{fig:structural_analysis} shows that higher-level layer removal affects semantic frequency groups unevenly: common/frequent categories tolerate 10L better than rare categories, while 9L sharply reduces all groups.
The token panels show the complementary diagnostic: L2-based token retention keeps cross-layer spatial stability high, preserves object coverage at aggressive sparsity, and remains stronger than attention/entropy-based dropping on three ODinW stress domains.
Together, these results motivate conservative transformer compression.

\begin{figure}[ht]
    \centering
    \includegraphics[width=\linewidth]{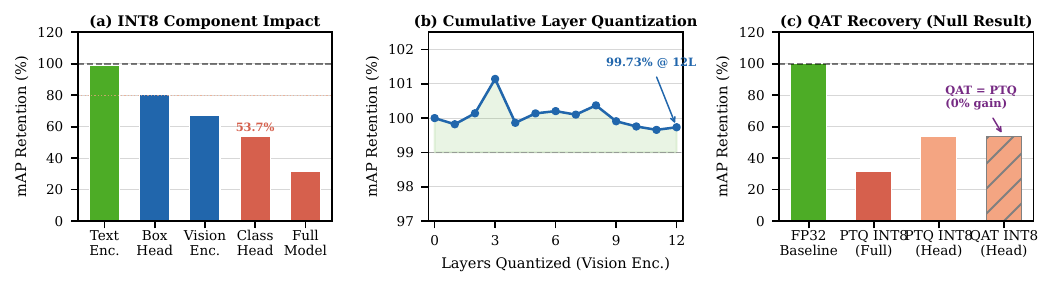}
    \caption{INT8 diagnosis for OWLv2. Component-level PTQ localizes the main loss to the class-head/full-model path; cumulative vision-layer quantization remains near the FP32 baseline; lightweight QAT does not recover the rejected head quantization path.}
    \label{fig:int8_diagnostic}
\end{figure}

Figure~\ref{fig:int8_diagnostic} localizes precision failure: isolated text encoding and cumulative vision-layer quantization are comparatively stable, but class-head/full-model PTQ loses most of the detection signal.
The QAT pilot does not recover this path, so SCOUT rejects naive full-model INT8 rather than treating it as a deployable optimization.
This failure is not a uniform transformer collapse: it is anatomically localized, and the deployment claim is tied to the measured robot gate rather than to compression metrics alone.

\begin{figure}[ht]
    \centering
    \includegraphics[width=\linewidth]{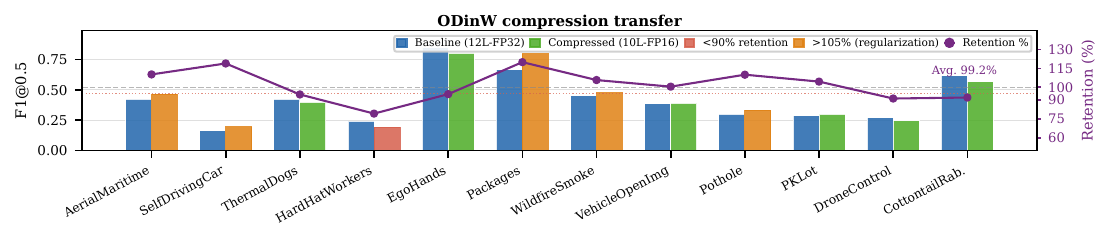}
    \caption{Robotics-domain transfer on 12 ODinW datasets. OWLv2 10L-FP16 preserves average F1, but the per-domain spread reveals deployment-sensitive failures such as HardHatWorkers, motivating domain-specific validation before robot use.}
    \label{fig:odinw_compression}
\end{figure}

Figure~\ref{fig:odinw_compression} checks transfer beyond COCO.
The 12-domain average F1 is stable after compression, and several domains improve, suggesting that moderate layer removal can act as a useful regularizer.
However, the per-domain spread reveals deployment-sensitive failures, so SCOUT reports both aggregate and domain-specific behavior.
For robot deployment, the sensor and object regime matters as much as the aggregate benchmark average; a configuration that is acceptable on the mean can still be risky in the domain that most resembles the robot's operating environment.

\begin{figure}[ht]
    \centering
    \includegraphics[width=\linewidth]{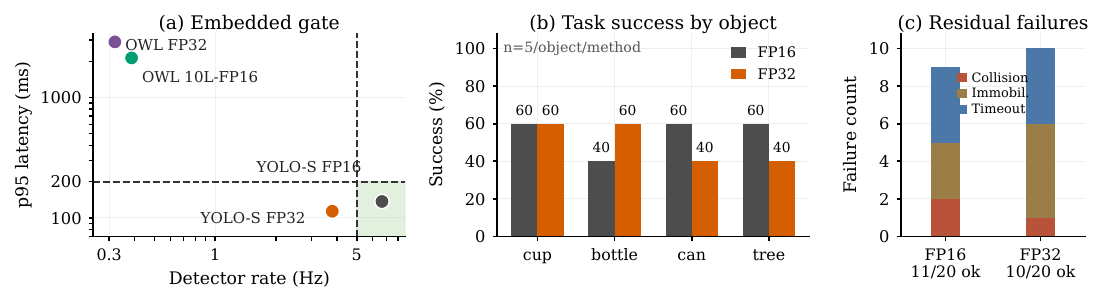}
    \caption{Embedded deployment gate and task metrics. (a) The shaded region satisfies the 5\,Hz and 200\,ms robot gates; only YOLO-World-S FP16 falls inside it, while FP32 remains a low-latency control that misses the update-rate budget. (b) Real-robot success by object across five \texttt{a}--\texttt{e} placements per method on the AgileX Simulation Table. (c) Residual failures after candidate semantic deployment are dominated by navigation events rather than semantic false-goal selection.}
    \label{fig:robot_gate}
\end{figure}

\textbf{Embedded deployment gates:}
Figure~\ref{fig:robot_gate} shows that the Jetson gate changes the benchmark decision.
OWL-family FP32 and 10L-FP16 run at 0.320 and 0.387\,Hz with p95 latencies of 2892\,ms and 2129\,ms, producing 62.6\,cm and 51.7\,cm perception gaps at 0.2\,m/s.
These gaps are far beyond the 4\,cm semantic-update budget, even though the compressed transformer survives the benchmark gate.
YOLO-World-S FP32 has low p95 latency (113.5\,ms) but is capped at 3.789\,Hz in the evaluated robot configuration, yielding a 5.3\,cm gap.
YOLO-World-S FP16 is the only evaluated configuration satisfying the robot-derived embedded gate: 6.667\,Hz, 136.9\,ms p95 latency, and a 3.0\,cm gap.
The task panels use the four-object real-robot trials on the AgileX Simulation Table to show what remains after a detector passes the embedded gate.

\textbf{Closed-loop robot behavior:}
Appendix Fig.~\ref{fig:gap_sensitivity} explains why transformer configurations are not advanced to continuous closed-loop trials: at sub-Hz update rates, satisfying the 4\,cm budget would require stop-and-detect behavior or severe speed reduction.
We run physical trials for gate-passing YOLO-World-S FP16 and include FP32 as a precision-control condition.
FP32 does not satisfy the perception-gap budget in the evaluated robot configuration, so its physical runs are interpreted as a control rather than as the SCOUT-selected deployment.
Across 40 controlled real-robot runs on the AgileX Simulation Table, with four objects and five marked placements per method, no semantic false-goal selections were logged for YOLO-World-S.
FP16 succeeded in 11/20 trials and failed due to collision (2), immobilization (3), and timeout (4); FP32 succeeded in 10/20 and failed due to collision (1), immobilization (5), and timeout (4).
Thus, passing the perception gate is necessary for embedded OVD search, but whole-task success still depends on navigation robustness, object geometry, recovery, and local planning.
Appendix Fig.~\ref{fig:robot_qualitative} shows a representative search-to-approach sequence.
The remaining failures point to safer local planning, larger collision margins, and more reliable recovery rather than to a higher-mAP but sub-Hz detector.

\section{Limitations}
\label{sec:limitations}

The study is intentionally scoped to resource-constrained mobile search with one embedded platform and the controlled physical AgileX Simulation Table arena.
The robot runs use four target classes and repeated \texttt{a}--\texttt{e} placements from a fixed start pose, which controls detector/runtime comparisons but does not yet characterize open-ended homes, heavy clutter, moving people, reflective objects, or large floor-plan variation.
The transformer OVD configurations are not run in closed-loop motion because their measured sub-Hz Jetson rates violate the deployment gate; this is the correct SCOUT decision for the evaluated robot, but it prevents a matched task-success comparison under identical autonomy timing.
Unity provides a useful indoor simulation domain for prompt and object-placement tests, but its visual distribution is not a substitute for a large real-image benchmark from the same robot camera.
The compression conclusions are also bounded: the INT8 and token-sparsification results diagnose the evaluated OWLv2/OWL-style path, not all transformer OVDs or quantization methods.
More aggressive recovery methods such as mixed precision, SmoothQuant-style activation scaling, TensorRT-specific kernels, or distillation may move the transformer frontier.
SCOUT's claim is that such methods should be accepted only after they satisfy the same robot-facing gates: retained semantic utility, embedded latency tails, memory/power/thermal feasibility, perception gap, and closed-loop behavior.

\section{Conclusion}

SCOUT reframes open-vocabulary detector deployment as a robot-aware selection problem.
Across dataset benchmarks, Unity simulation, Jetson profiling, and real-robot runs on the AgileX Simulation Table, the deployable configuration is the one that satisfies the perception-rate, latency, resource, and closed-loop gates, not simply the highest static detector score.
In our stack, OWLv2/OWL-style transformer variants retain strong benchmark behavior but produce half-meter robot perception gaps, while YOLO-World-S FP16 reaches 6.67\,Hz, 136.9\,ms p95 latency, and a 3.0\,cm gap.
OVD robot papers should therefore report perception gap, latency tails, resource envelopes, and task failure modes alongside mAP/F1.

\clearpage
\bibliography{cite_final}

\clearpage
\appendix
\setcounter{figure}{0}
\setcounter{table}{0}
\renewcommand{\thefigure}{A\arabic{figure}}
\renewcommand{\thetable}{A\arabic{table}}
\section{Appendix}
\newcommand{\appTableSetup}{\small\setlength{\tabcolsep}{4pt}\renewcommand{\arraystretch}{1.05}}

\subsection{SCOUT Pipeline Details}

\begin{algorithm}[H]
\caption{SCOUT deploy/reject deployment procedure.}
\label{alg:app_scout}
\begin{algorithmic}[1]
\STATE \textbf{Input:} candidate models $\mathcal{M}$, compression operators $\mathcal{C}$, datasets $\mathcal{D}$, robot constraints $(R_{\min}, f_{\min}, \ell_{\max}, M_{\max})$
\STATE \textbf{Output:} deployable configuration $(m^\star,c^\star)$ or diagnostic rejection report
\FOR{each model $m \in \mathcal{M}$}
  \STATE Measure open-vocabulary benchmark performance, latency, memory, and operator support.
  \FOR{each structural configuration $c_s \in \mathcal{C}_{\mathrm{struct}}(m)$}
    \STATE Evaluate $R_D(m,c_s)$ on COCO/LVIS/OOD subsets and record layer/token failure diagnostics.
  \ENDFOR
  \FOR{each precision configuration $c_p \in \mathcal{C}_{\mathrm{prec}}(m)$}
    \STATE Evaluate FP16/PTQ-INT8 and run component-level sensitivity tests when retention falls below threshold.
    \STATE If PTQ-INT8 fails, test practical QAT or mark SmoothQuant/mixed precision as required recovery paths.
  \ENDFOR
  \STATE Keep configurations satisfying $R_D \geq R_{\min}$ and $M \leq M_{\max}$.
\ENDFOR
\STATE Deploy surviving configurations on the embedded robot and accept only if $f_{\mathrm{det}}\geq f_{\min}$ and $\ell_{95}\leq \ell_{\max}$.
\end{algorithmic}
\end{algorithm}

\subsection{Perception-Gap Sensitivity}

\begin{figure}[ht]
    \centering
    \includegraphics[width=\linewidth]{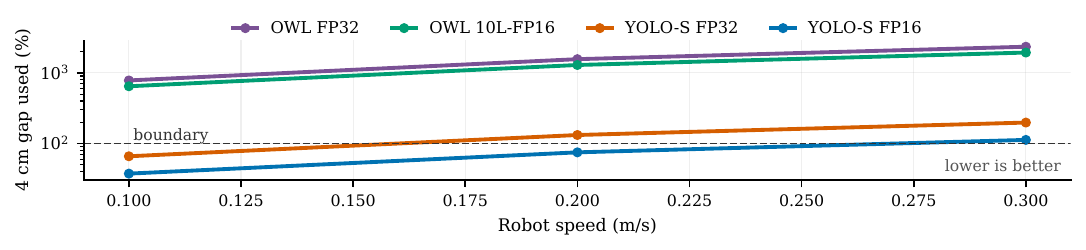}
    \caption{Perception-gap sensitivity using measured detector rates. The deployment decision is speed-dependent: sub-Hz transformer detectors exceed the 4\,cm gap budget across all tested speeds, so satisfying the same physical budget would require stop-and-detect behavior or severe speed reduction. YOLO-World-S FP16 remains close to the closed-loop regime at the operating speed.}
    \label{fig:gap_sensitivity}
\end{figure}

\subsection{Detailed Compression Tables}

\begin{table}[H]
    \centering
    \appTableSetup
    \caption{OWLv2 compression on COCO val2017.}
    \label{tab:app_compression}
    \begin{tabular}{@{}lcccc@{}}
        \toprule
        \textbf{Config} & \textbf{mAP (\%)} & \textbf{Retention} & \textbf{FPS} & \textbf{Speedup} \\
        \midrule
        12L-FP32 & 49.4 & 100.0\% & 7.4 & 1.00$\times$ \\
        12L-FP16 & 49.3 & 99.8\% & 15.7 & 2.12$\times$ \\
        10L-FP16 & 47.9 & 96.9\% & 18.6 & 2.51$\times$ \\
        9L-FP16 & 40.5 & 82.0\% & 20.5 & 2.77$\times$ \\
        8L-FP16 & 18.4 & 37.3\% & 22.9 & 3.09$\times$ \\
        \bottomrule
    \end{tabular}
\end{table}

\begin{table}[H]
    \centering
    \appTableSetup
    \caption{Structural compression outcomes on COCO in FP32.}
    \label{tab:app_structural_pruning}
    \begin{tabular}{@{}lcccc@{}}
        \toprule
        \textbf{Method} & \textbf{mAP (\%)} & \textbf{Retention} & \textbf{FPS} & \textbf{Speedup} \\
        \midrule
        Baseline (12L) & 49.4 & 100.0\% & 7.4 & 1.00$\times$ \\
        Layer removal (10L) & 47.9 & 96.9\% & 8.5 & 1.15$\times$ \\
        Magnitude prune 20\% & 48.0 & 97.3\% & 7.5 & 1.01$\times$ \\
        Magnitude prune 30\% & 42.5 & 86.1\% & 7.5 & 1.01$\times$ \\
        Head prune (10 heads) & 2.4 & 4.9\% & 7.4 & 1.00$\times$ \\
        Head prune (8 heads) & 0.5 & 0.9\% & 7.8 & 1.05$\times$ \\
        \bottomrule
    \end{tabular}
\end{table}

\begin{table}[H]
    \centering
    \appTableSetup
    \caption{INT8 quantization impact by component (OWLv2, COCO diagnostic subset).}
    \label{tab:app_int8_components}
    \begin{tabular}{@{}lcc@{}}
        \toprule
        \textbf{Component} & \textbf{Subset mAP (\%)} & \textbf{Retention} \\
        \midrule
        FP32 Baseline & 3.18 & 100.0\% \\
        Text encoder INT8 & 3.15 & 98.9\% \\
        Box head INT8 & 2.55 & 80.4\% \\
        Vision encoder INT8 & 2.13 & 67.1\% \\
        Class head INT8 & 1.71 & 53.7\% \\
        Full model INT8 & 0.99 & 31.2\% \\
        \bottomrule
    \end{tabular}
\end{table}

\begin{figure}[H]
    \centering
    \includegraphics[width=\linewidth]{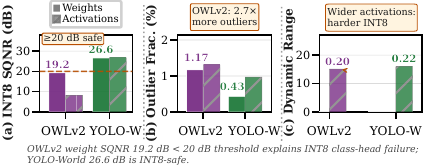}
    \caption{Weight and activation distribution comparison between OWLv2 and YOLO-World, retained as supporting evidence for the INT8 diagnosis.}
    \label{fig:app_wt_act}
\end{figure}

\subsection{Token, LVIS, and OOD Details}

\begin{table}[H]
    \centering
    \appTableSetup
    \caption{Token sparsification on COCO with OWLv2 FP16 baseline.}
    \label{tab:app_coco_token}
    \begin{tabular}{@{}lccc@{}}
        \toprule
        \textbf{Configuration} & \textbf{mAP (\%)} & \textbf{Retention} & \textbf{FPS} \\
        \midrule
        Baseline FP16 & 49.4 & 100.0\% & 15.7 \\
        Naive drop 25\% & 44.9 & 90.9\% & 12.9 \\
        Det-aware drop 25\% & 41.3 & 83.6\% & 6.6 \\
        Naive drop 40\% & 43.4 & 87.9\% & 20.7 \\
        Det-aware drop 40\% & 35.3 & 71.5\% & 9.2 \\
        \bottomrule
    \end{tabular}
\end{table}

\begin{table}[H]
    \centering
    \appTableSetup
    \caption{Rare/common/frequent class F1 under cumulative layer removal (LVIS).}
    \label{tab:app_lvis_layers}
    \begin{tabular}{@{}lcccc@{}}
        \toprule
        \textbf{Config} & \textbf{Layers Removed} & \textbf{Rare F1} & \textbf{Common F1} & \textbf{Freq F1} \\
        \midrule
        Baseline (12L) & -- & 0.234 & 0.333 & 0.409 \\
        11L & \{11\} & 0.228 & 0.346 & 0.391 \\
        10L & \{10,11\} & 0.208 & 0.369 & 0.388 \\
        9L & \{9,10,11\} & 0.141 & 0.262 & 0.285 \\
        8L & \{8--11\} & 0.155 & 0.280 & 0.277 \\
        \midrule
        \multicolumn{2}{l}{\textit{Layer 0 only}} & $<0.001$ & $<0.001$ & $<0.001$ \\
        \bottomrule
    \end{tabular}
\end{table}

\begin{table}[H]
    \centering
    \appTableSetup
    \caption{OWLv2 compression on ODinW robotics datasets (F1@IoU$>$0.5). Retention is computed per domain; the average row reports mean F1 and mean per-domain retention, so the retention value need not equal the ratio of the two mean F1 values.}
    \label{tab:app_odinw}
    \begin{tabular}{@{}lccc@{}}
        \toprule
        \textbf{Dataset} & \textbf{Base F1} & \textbf{Comp F1} & \textbf{Retention} \\
        \midrule
        AerialMaritimeDrone & 0.421 & 0.464 & 110.3\% \\
        selfdrivingCar & 0.164 & 0.195 & 119.2\% \\
        thermalDogsAndPeople & 0.424 & 0.400 & 94.3\% \\
        HardHatWorkers & 0.240 & 0.190 & 79.0\% \\
        EgoHands & 0.848 & 0.802 & 94.5\% \\
        Packages & 0.667 & 0.800 & 120.0\% \\
        WildfireSmoke & 0.452 & 0.478 & 105.8\% \\
        VehiclesOpenImages & 0.386 & 0.388 & 100.6\% \\
        pothole & 0.300 & 0.330 & 110.2\% \\
        PKLot & 0.287 & 0.300 & 104.5\% \\
        DroneControl & 0.270 & 0.246 & 91.1\% \\
        CottontailRabbits & 0.618 & 0.568 & 91.9\% \\
        \midrule
        \textbf{Average} & 0.390 & 0.397 & 99.2\% \\
        \bottomrule
    \end{tabular}
\end{table}

\begin{table}[H]
    \centering
    \appTableSetup
    \caption{Token sparsification on ODinW (F1@IoU$>$0.5).}
    \label{tab:app_odinw_token}
    \begin{tabular}{@{}lcccc@{}}
        \toprule
        \textbf{Config} & \textbf{Aerial} & \textbf{HardHat} & \textbf{Thermal} & \textbf{Avg} \\
        \midrule
        Baseline FP16 & 0.427 & 0.243 & 0.424 & 0.365 \\
        Naive drop 25\% & 0.446 & 0.266 & 0.444 & 0.385 \\
        Det-aware 25\% & 0.387 & 0.249 & 0.113 & 0.249 \\
        \bottomrule
    \end{tabular}
\end{table}

\subsection{Unity, Prompt, and Robot Details}

\begin{figure}[H]
    \centering
    \includegraphics[width=\linewidth]{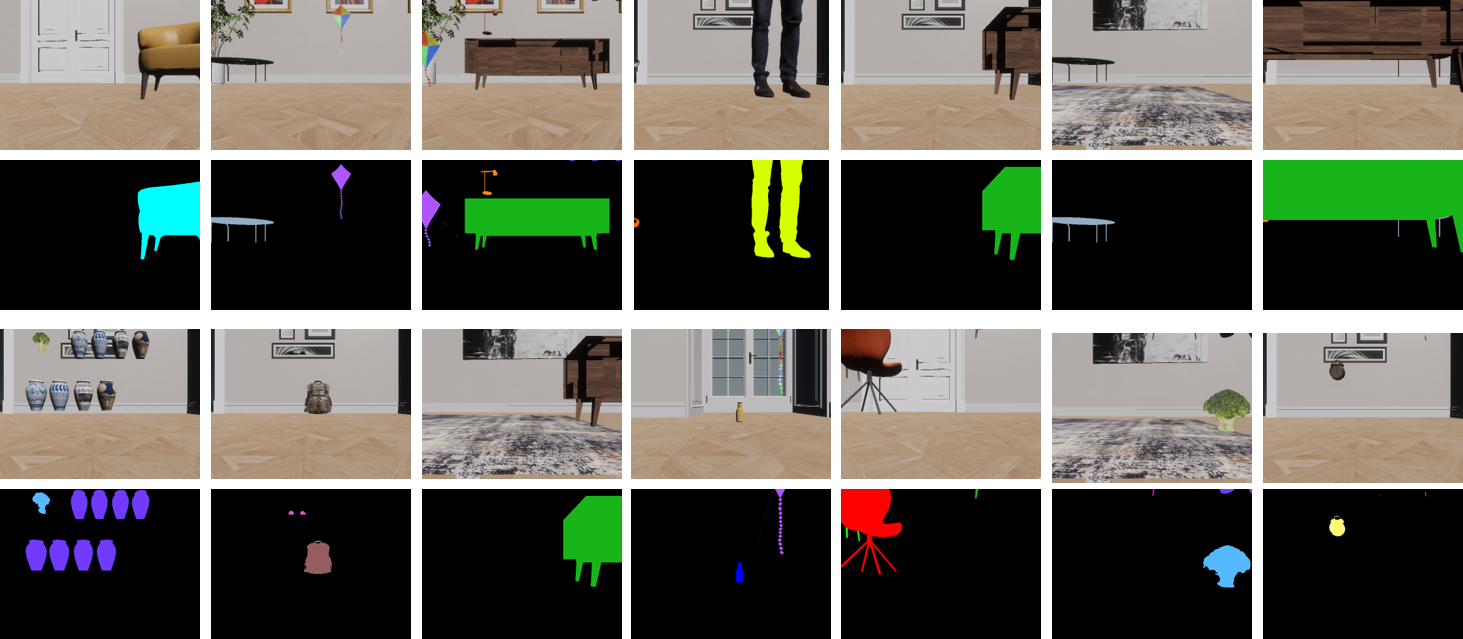}
    \caption{Unity synthetic dataset visualization. Representative RGB frames are paired with semantic masks, showing the controlled indoor robot-view domain used for prompt robustness and object-transfer evaluation.}
    \label{fig:app_unity_dataset}
\end{figure}

\begin{figure}[H]
    \centering
    \includegraphics[width=\linewidth]{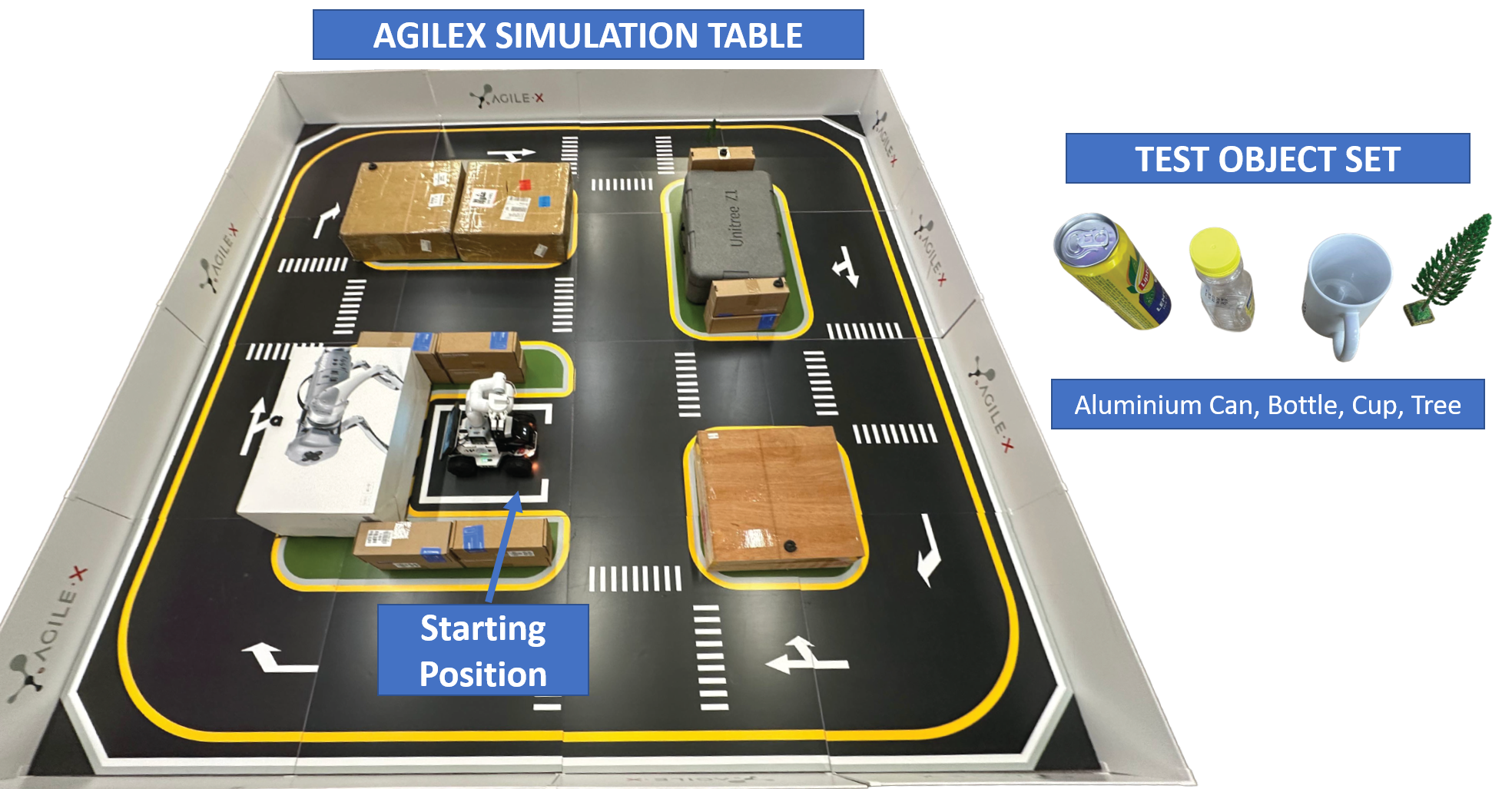}
    \caption{Physical AgileX Simulation Table setup for closed-loop real-robot trials. The robot starts from the marked pose and searches for one of four target classes: aluminium can, bottle, cup, or tree.}
    \label{fig:app_experimental_setup}
\end{figure}

\begin{figure}[H]
    \centering
    \includegraphics[width=\linewidth]{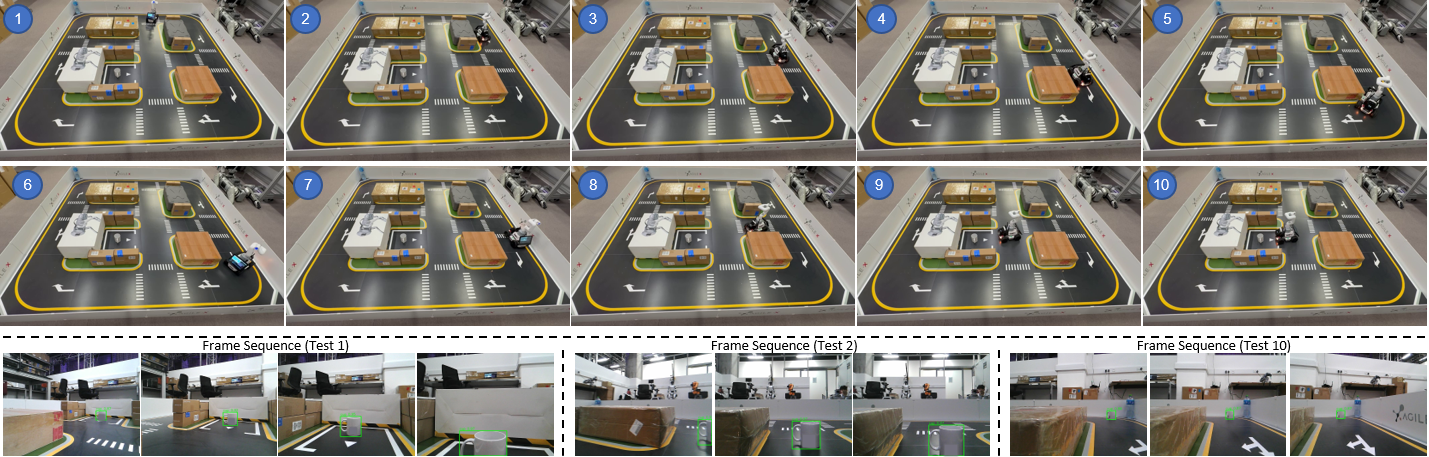}
    \caption{Qualitative AgileX LIMO execution with YOLO-World-S. The top strip shows the physical AgileX Simulation Table arena trajectory over a representative run; the bottom strip shows camera detections that trigger the switch from frontier search to target approach.}
    \label{fig:robot_qualitative}
\end{figure}

\begin{table}[H]
    \centering
    \appTableSetup
    \caption{Unity indoor dataset evaluation.}
    \label{tab:app_unity}
    \begin{tabular}{@{}lcccc@{}}
        \toprule
        \textbf{Model} & \textbf{Precision} & \textbf{Recall} & \textbf{F1} & \textbf{FPS} \\
        \midrule
        OWLv2 Baseline (12L, FP32) & 0.134 & 0.458 & 0.207 & 3.6 \\
        OWLv2 Optimized (10L, FP16) & 0.138 & 0.467 & 0.213 & 4.9 \\
        YOLO-World-X (FP32) & 0.232 & 0.339 & 0.275 & 46.8 \\
        YOLO-World-X (FP16) & 0.232 & 0.338 & 0.275 & 51.9 \\
        \bottomrule
    \end{tabular}
\end{table}

\begin{table}[H]
    \centering
    \appTableSetup
    \caption{Prompt sensitivity on Unity (200 samples). Impossible prompts expect no detections; above-threshold detections are hallucinations.}
    \label{tab:app_prompt_sensitivity}
    \begin{tabular}{@{}lccc@{}}
        \toprule
        \textbf{Model} & \textbf{Basic F1} & \textbf{Attr F1} & \textbf{$\Delta$F1} \\
        \midrule
        OWLv2 Baseline & 0.642 & 0.595 & -4.7\% \\
        OWLv2 Optimized (10L-FP16) & 0.611 & 0.550 & -6.1\% \\
        YOLO-World-X & 0.624 & 0.591 & -3.3\% \\
        \bottomrule
    \end{tabular}
\end{table}

\begin{table}[H]
    \centering
    \appTableSetup
    \caption{Pooled real-robot outcomes on the AgileX Simulation Table from the standardized LIMO trial runner. Each YOLO-World-S precision condition is evaluated on four object classes across five \texttt{a}--\texttt{e} placements; latency-only transformer rows are excluded from robot success rates and used only for embedded detector profiling.}
    \label{tab:app_robot_outcomes}
    \begin{tabular}{@{}lccccc>{\raggedright\arraybackslash}p{1.42in}@{}}
        \toprule
        \textbf{Config.} & \textbf{N} & \textbf{Success} & \textbf{95\% CI} & \textbf{Detect} & \textbf{Goal} & \textbf{Failure reasons} \\
        \midrule
        YOLO-S FP16 & 20 & 11/20 & 34.2--74.2\% & 14.5\,s & 93.1\,s & collision:2; immobilization:3; timeout:4 \\
        YOLO-S FP32 & 20 & 10/20 & 29.9--70.1\% & 19.2\,s & 47.9\,s & collision:1; immobilization:5; timeout:4 \\
        \bottomrule
    \end{tabular}
\end{table}

\begin{figure}[H]
    \centering
    \includegraphics[width=\linewidth]{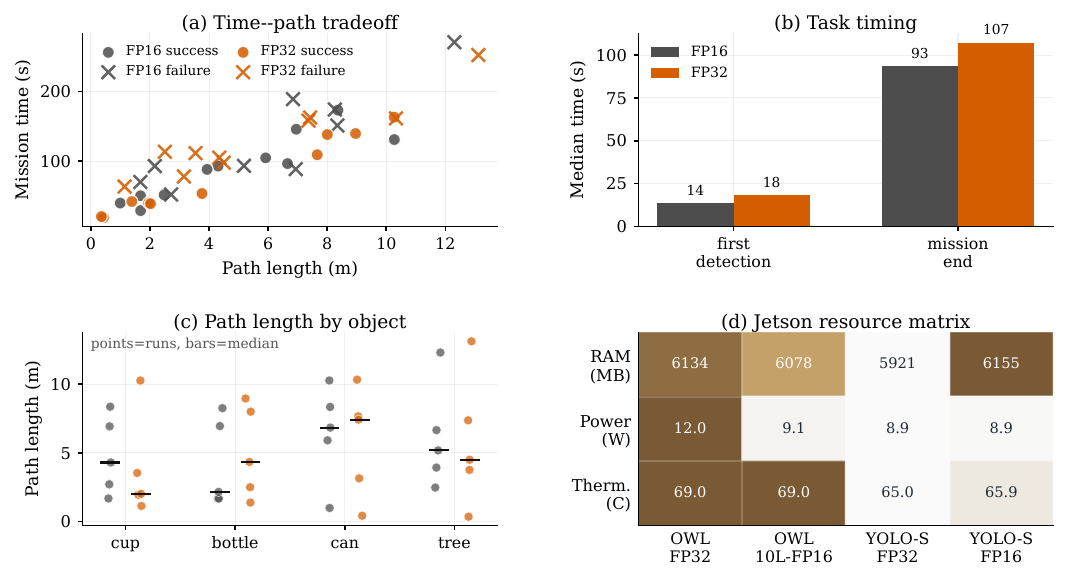}
    \caption{Additional diagnostics from the 40 physical AgileX Simulation Table trials. (a) Mission time versus path length separates short successful approaches from long navigation/recovery-heavy runs. (b) Median first-detection and mission-end times summarize task timing. (c) Per-object path-length spread shows the effect of \texttt{a}--\texttt{e} placement geometry. (d) Jetson resource matrix reports RAM, power, and thermal telemetry for the profiled detector configurations.}
    \label{fig:app_robot_task_diagnostics}
\end{figure}

\end{document}